%% file: main.tex
\documentclass{article} 
\usepackage{preprint,times}
\usepackage{amsmath,amssymb,mathtools}
\usepackage{booktabs,multirow,tabularx,array}
\usepackage{xspace}
\usepackage{graphicx}
\usepackage{xcolor,colortbl}
\usepackage{enumitem,microtype}
\usepackage[hidelinks,hypertexnames=false]{hyperref}
\usepackage{url}
\usepackage{tikz}
\usetikzlibrary{arrows.meta,positioning,fit,calc,matrix,shapes.geometric}
\usepackage[most]{tcolorbox}
\usepackage{float}
\floatstyle{ruled}
\newfloat{algorithm}{htbp}{loa}
\floatname{algorithm}{Algorithm}
\floatstyle{plain}
\newenvironment{algorithmic}[1][]{\begin{enumerate}[label=\footnotesize\arabic*:,leftmargin=1.5em,labelsep=.5em,itemsep=0pt,parsep=0pt]}{\end{enumerate}}
\newcommand{\Require}{\item[]\hspace*{-1.5em}\textbf{Require:}\space}
\newcommand{\State}{\item}
\usepackage{pgfplots}
\usepgfplotslibrary{groupplots}
\pgfplotsset{compat=1.18}

\definecolor{light}{RGB}{243,247,250}
\definecolor{deepblue}{RGB}{54,87,123}
\definecolor{deepred}{RGB}{148,63,62}
\definecolor{deepgreen}{RGB}{62,112,83}
\definecolor{amber}{RGB}{184,116,45}
\newcommand{\Conds}{\mathcal{C}}
\newcommand{\Acts}{\mathcal{A}}

\newcommand{\cf}{\operatorname{cf}}
\newcommand{\RTA}{\mathrm{RTA}}
\newcommand{\PCG}{\mathrm{PCG}}

\newcommand{\BCA}{\mathrm{BCA}}
\newcommand{\method}{\textsc{Bottleneck Distillation}\xspace}

\input{math_commands.tex}

\title{Bottleneck Certificates: Counterfactual Distillation\\for Readiness-Aware Long-Horizon LLM Agents}

\author{\textbf{Yiyang Zhao$^{1}$, Qingxuan Le$^{1}$, Mingxi Zou$^{1}$, Lizhen Qu$^{2}$, Zenglin Xu$^{1,3}$}\\[4pt]
$^{1}$Fudan University, China\quad $^{2}$Monash University, Australia\\
$^{3}$Shanghai Academy of AI for Science, China}
\hypersetup{pdftitle={Bottleneck Certificates: Counterfactual Distillation for Readiness-Aware Long-Horizon LLM Agents},pdfauthor={Yiyang Zhao, Qingxuan Le, Mingxi Zou, Lizhen Qu, Zenglin Xu}}
\begin{document}

\maketitle

\begin{abstract}

Long-horizon LLM agents often fail not because they lack the ability to act, but because they act before the prerequisites for successful execution are satisfied. Existing outcome-based reinforcement learning provides limited supervision about when an agent should prepare rather than commit. We study this problem through \emph{readiness bottlenecks}: route-dependent conditions whose completion can change the value of subsequent actions. To measure their impact, we compare downstream outcomes after verified prerequisite completion against matched controls. Because such interventions are too costly for dense training, we introduce \emph{readiness certificates}, compact grounded representations of prerequisite states, and use a teacher's action-preference changes under counterfactual certificates to construct a readiness-specific learning signal. We validate these surrogate signals against real completions and distill the resulting supervision into a student policy alongside outcome reinforcement learning. Experiments across diverse long-horizon agent benchmarks show that \emph{Bottleneck Distillation} consistently improves task success and reduces premature commitment, with benefits extending to unseen readiness structures and automatically constructed prerequisites. Our findings demonstrate that grounded readiness signals can provide effective supervision for teaching language agents not only \emph{how} to act, but also \emph{when} to act.
See our code at \href{https://github.com/leonardeee/BOTTLENECK-CERTIFICATES}{here}. 
\end{abstract}

\section{Introduction}

\textbf{Many agent failures are failures of readiness.} A research agent can produce a fluent answer before retrieving the evidence that supports it. A customer-service agent can issue a refund before verifying eligibility. A stateful tool agent can modify an object before observing the state that determines which operation is appropriate. A scientific agent can launch an analysis before checking that the required variables, controls, or assumptions are in place. In each case, the agent may possess the capability needed to finish the task; what fails is the transition from preparation to execution.

This failure mode spans modern agent benchmarks. $\tau$-bench and $\tau^2$ combine user goals, policies, and state-changing APIs \citep{yao2025taubench,barres2025tau2}; MAC-Bench introduces adversarial compliance pressure \citep{zhao2026macbench}; ToolSandbox and AppWorld-UL stress state acquisition, clarification, and confirmation \citep{lu2025toolsandbox,chen2026appworldul}; $\tau$-Knowledge and GAIA require evidence before reliable answers \citep{shi2026tauknowledge,mialon2024gaia,qi2026towards}. Scientific-discovery agents expose the same structure at longer horizons: ScienceAgentBench evaluates data-driven scientific workflows \citep{chen2025scienceagentbench}, SciAgentGym stresses multi-step scientific tool orchestration \citep{shen2026sciagentgym}, and DiscoveryBench formalizes data-driven hypothesis discovery \citep{majumder2024discoverybench}. Terminal reward tells us whether the trajectory worked; it does not identify which unresolved prerequisite currently blocks a productive route.

We call such a prerequisite a \textbf{readiness bottleneck}. The concept is route-relative. A task can admit several successful pathways while each individual pathway contains conditions that are non-redundant within that route. This structure is naturally captured by Mackie's INUS logic and the sufficient-component view \citep{mackie1965,rothman1976}: a condition can be insufficient on its own and unnecessary globally, yet still be indispensable inside one viable sufficient configuration. This makes readiness a more precise object than generic ``progress'': the relevant question is which unresolved condition changes what the agent can profitably do next and what the remaining trajectory can ultimately achieve.

The most faithful way to answer that question is to \emph{complete the prerequisite}. From a checkpointed state, execute a verified completion operator, retain the observations and history produced by that execution, and compare the continuation against an equal-budget control. We formalize the resulting long-horizon difference as \textbf{Bottleneck Completion Advantage} (BCA), defined directly in terms of the benchmark-normalized terminal outcome, and estimate it empirically through \textbf{Prerequisite Completion Gain} (PCG). Real completion therefore defines the semantic and outcome consequences of clearing a bottleneck.

Real completion is too expensive to evaluate for every candidate in every on-policy state. Our key idea is to compress the post-completion state into a \textbf{readiness certificate}. A certificate records the grounded prerequisite semantics, its entity bindings, and whether the corresponding gate is resolved. It is a decision-relevant semantic summary: rather than replaying the trajectory that established the prerequisite, it represents the completed condition in compact form. Its usefulness is an empirical question, so we directly test whether it preserves the action-policy consequence of real completion.

Concretely, a synchronized privileged teacher is evaluated twice on the same interaction history: once with the factual open certificate and once with the matched completed certificate. Their log-policy contrast defines \textbf{Readiness-to-Action} (RTA). Independently, the environment is forked and the prerequisite is actually completed, producing a new observation/history context. We compare the certificate-induced action shift with this real-completion-induced shift, and separately compare RTA magnitude with PCG. The first test measures \emph{semantic fidelity}: does the compact certificate preserve the direction in which real completion changes the decision? The second measures \emph{value fidelity}: does certificate sensitivity identify conditions whose actual completion improves downstream return? Across 2,643 audited state--condition pairs, the original certificate-informed shifts have cosine alignment 0.78, while a separate independent no-table audit yields 0.59 on 300 stratified pairs; RTA sensitivity correlates with PCG at $\rho=0.66$; the six-family macro-average PCG is +14.8 points.

This surrogate view yields a simple learning pipeline. Real completion provides the audit target; the readiness certificate provides the cheap training interface. We aggregate calibrated RTA contrasts into a readiness-specific advantage proxy, construct a KL-regularized target action distribution, and update the student policy by distilling that target alongside outcome-based GRPO. The surrogate supplies the training signal, while the student policy is the object being optimized. Candidate templates are proposed offline from domain artifacts and grounded online with executable checkers, so the method ranks behaviorally consequential prerequisites within a structured candidate space. The trained student requires neither certificates nor privileged state at inference.

The experiments follow this same chain. We first establish that real completion changes downstream return and exhibits route-relative bottleneck signatures. We then test whether readiness certificates preserve real completion's action effect and whether their sensitivity predicts completion value, including within-family calibration and negative candidates. Finally, we evaluate whether the resulting training signal improves success under matched privilege and compute, transfers across OOD readiness structure and thinking models, and remains effective with automatically constructed candidates.

The paper is organized around three questions: Does actually satisfying a prerequisite improve downstream return? Can a short certificate reproduce the resulting change in action preferences? And can that calibrated change be used to teach an agent when to prepare rather than commit? We separate real-completion validation from the inexpensive supervision used during training.

Our contributions are:
\begin{itemize}[leftmargin=1.35em,itemsep=1pt,topsep=2pt]
    \item We formulate \textbf{readiness bottlenecks} as route-relative prerequisites with a measurable long-horizon completion value and derive controlled signatures for route readiness and pathway substitution.
    \item We introduce \textbf{readiness certificates} as compact semantic surrogates for post-completion contexts, and validate them through both certificate-to-real policy-shift fidelity and RTA-to-PCG value calibration.
    \item We turn calibrated certificate contrasts into \textbf{Bottleneck Distillation}, which directly optimizes the student policy using readiness-specific supervision alongside outcome RL, improving success and commitment timing across nine agent benchmarks without privileged readiness information at inference.
\end{itemize}

\begin{figure}[t]
\centering
\includegraphics[width=\linewidth]{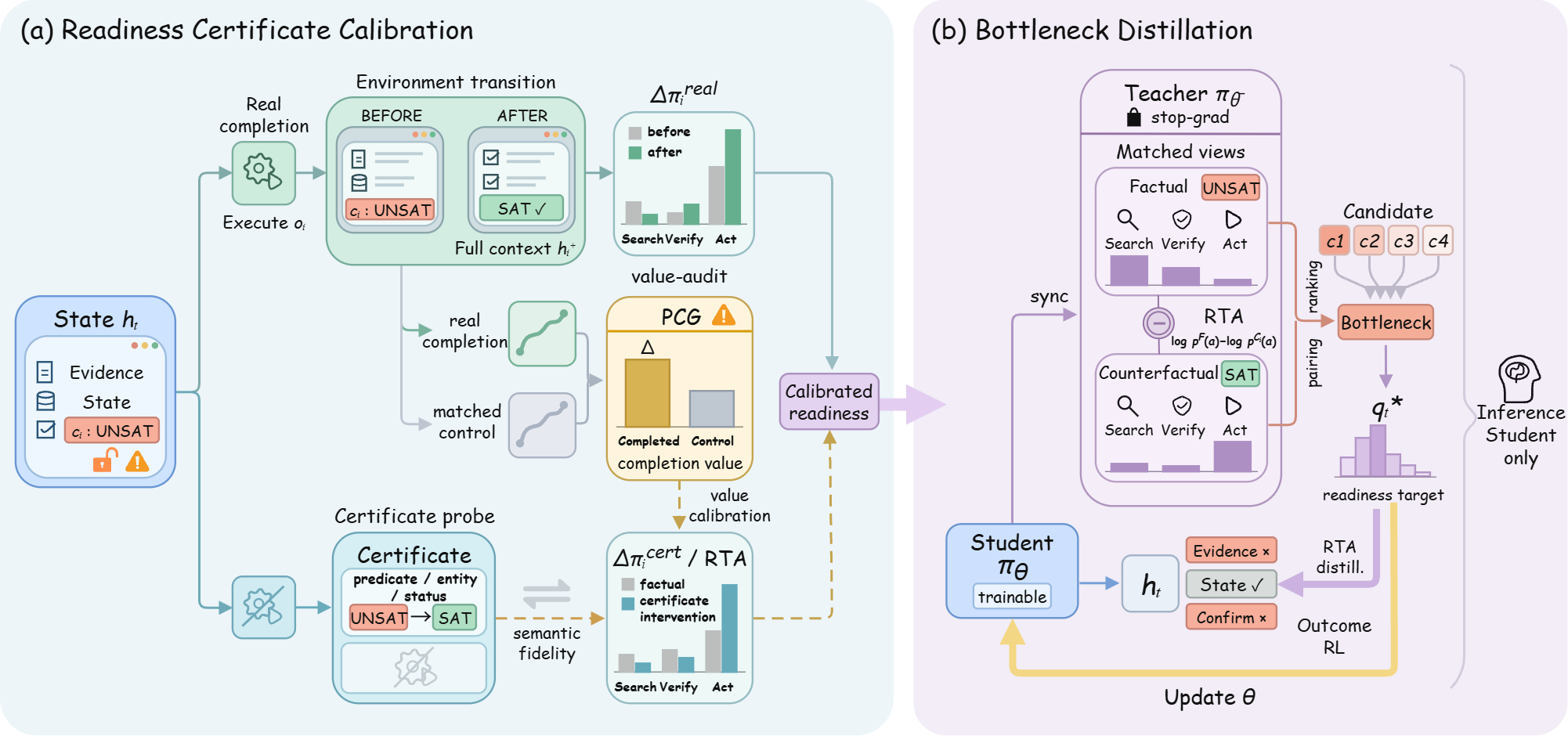}
\caption{
\textbf{Overview of Readiness Certificate Calibration and Bottleneck Distillation.}
\textbf{(a) Readiness certificate calibration.}
Starting from an unresolved prerequisite $c_i$, real completion executes the verified operator $o_i$ and exposes the full post-completion context, defining the real policy shift $\Delta\pi_i^{\mathrm{real}}$ and the downstream completion value measured by PCG against a matched control.
In parallel, a compact readiness certificate counterfactually changes only $c_i$ from \texttt{UNSAT} to \texttt{SAT}, inducing the certificate shift $\Delta\pi_i^{\mathrm{cert}}$ and Readiness-to-Action (RTA).
We validate the surrogate through \emph{semantic fidelity}, aligning $\Delta\pi_i^{\mathrm{cert}}$ with $\Delta\pi_i^{\mathrm{real}}$, and \emph{value calibration}, relating RTA sensitivity to PCG.
\textbf{(b) Bottleneck Distillation.}
A synchronized stop-gradient teacher evaluates matched factual (\texttt{UNSAT}) and counterfactual (\texttt{SAT}) certificate views of student-generated states.
Their RTA contrasts identify and rank unresolved bottlenecks, which are aggregated into a readiness-aware target policy $q_t^{*}$ and distilled into the trainable student alongside outcome RL.
Certificates and privileged teacher information are used only during training; inference uses the student alone.
}
\label{fig:teaser}
\end{figure}

\section{Readiness Bottlenecks and Completion Value}

\paragraph{Route-relative task structure.}
Let $x_i(s)\in\{0,1\}$ indicate whether task-enabling condition $c_i$ is satisfied at state $s$, and let $U_k\in\{0,1\}$ denote the route-external success event collecting the remaining reasoning, execution, and stochastic factors for route $k$. An idealized multi-path task can be written as
\begin{equation}
Y=\bigvee_{k=1}^{K}\left(U_k\wedge\bigwedge_{i\in\mathcal P_k}x_i(s)\right),
\label{eq:dnf}
\end{equation}
where $\mathcal P_k$ is route $k$'s prerequisite set. A readiness bottleneck is an unresolved condition that belongs to at least one currently viable route. Equation~\ref{eq:dnf} motivates two testable signatures under a fixed-route / viable-route interpretation. First, within a fixed viable route, an unresolved non-redundant prerequisite constrains the route's attainable continuation success. Second, when newly introduced bypass routes are behaviorally reachable by the continuation policy and do not alter the focal completion operator, the marginal value of the focal prerequisite is expected to decrease as those alternative routes become available. We test both signatures empirically rather than treating them as unconditional algebraic consequences of Eq.~\ref{eq:dnf}.

\paragraph{Real completion defines bottleneck value.}
Let $R\in[0,1]$ denote the benchmark-normalized terminal outcome; for binary tasks $R$ is the success indicator, while graded benchmarks retain their normalized score. For a verified temporally extended completion operator $o_i$ and an equal-budget control $o_i^0$ that leaves $c_i$ unresolved \citep{sutton1999options}, define the terminal-outcome option value
\begin{equation}
Q_R^\pi(h_t,o):=\mathbb E_\pi[R\mid h_t,o],\qquad
\BCA_{t,i}^\pi:=Q_R^\pi(h_t,o_i)-Q_R^\pi(h_t,o_i^0).
\label{eq:bca}
\end{equation}
BCA is therefore relative to the current history, continuation policy, and specified completion/control pair. Because $Q_R^\pi$ evaluates the terminal outcome after the temporally extended operator and subsequent continuation, it includes all downstream state, observation, history, and action changes induced by completion.

With $M$ independent continuations from each matched branch, we estimate Eq.~\ref{eq:bca} by
\begin{equation}
\widehat{\PCG}_{t,i}
=\frac{1}{M}\sum_{m=1}^{M}R_{t,i}^{+,m}
-\frac{1}{M}\sum_{m=1}^{M}R_{t,i}^{0,m},
\label{eq:pcg}
\end{equation}
where $R_{t,i}^{+,m}$ and $R_{t,i}^{0,m}$ are terminal outcomes from the real-completion and matched-control branches, respectively. Thus $\widehat{\PCG}_{t,i}$ is the direct Monte-Carlo estimator of $\BCA_{t,i}^\pi$; our audit uses $M=8$ continuations per branch (Appendix~\ref{app:pcg}).

\paragraph{Readiness certificates compress completion semantics.}
For dense learning, each grounded candidate is represented by a readiness certificate
\begin{equation}
\xi_{t,i}=(c_i,b_{t,i},z_{t,i}),\qquad
z_{t,i}\in\{\textsc{inactive},\textsc{sat},\textsc{unsat}\},
\label{eq:certificate}
\end{equation}
where $c_i$ specifies the prerequisite, $b_{t,i}$ binds its task entities, and $z_{t,i}$ records its grounded status. The certificate is a semantic abstraction of the full completion context: its purpose is to preserve the information needed to determine how the high-level action policy should change when the bottleneck is cleared. The real-completion audit directly tests this surrogate relation.

\section{Related Work}

\paragraph{Sequential credit and readiness.}
Temporal abstraction and hierarchical credit provide the closest decision-theoretic context \citep{sutton1999options,peng2026hiper}. AgentPro and ToolPRMBench provide process supervision \citep{deng2025agentpro,li2026toolprmbench}; BEACON assigns milestone-level temporal credit \citep{wang2026beacon}; Verified Critical Step Optimization tests action alternatives against final outcomes \citep{li2026cso}. Asking Before Acting, environment probing, Look Before You Leap, and WISE-Flow emphasize information gathering or prerequisites before execution \citep{chen2023asking,song2026envprobe,ye2026look,zhou2026wiseflow}. Our unit is an unresolved state predicate whose completion has a measurable continuation value.

\paragraph{Privileged on-policy supervision and semantic surrogates.}
OPSD and OPCD distill context-privileged teachers on student-induced states \citep{zhao2026opsd,ye2026opcd}; CREDIT, OPID, EDGE-OPD, and UCOB refine privileged supervision through input-, skill-, evidence-, or credit-aware signals \citep{shen2026credit,yang2026opid,lazaridis2026edge,tu2026ucob,zhao2026gem,zhao2026causally}. Our privileged object is a compact readiness certificate intended to stand in for the decision-relevant consequence of a richer post-completion context. Its role is established by fidelity to real completion: policy-shift alignment tests semantic preservation, while PCG calibration tests downstream value preservation. This also connects to analyses showing that privileged likelihood need not automatically equal outcome value \citep{nguyen2026privlikelihood} and motivates action-level rather than full-trace supervision for thinking models \citep{kaur2026rethinking}.

\paragraph{Scientific-discovery agents.}
ScienceAgentBench, DiscoveryBench, and SciAgentGym expose long workflows with explicit dependencies among data inspection, tool execution, validation, and interpretation \citep{chen2025scienceagentbench,majumder2024discoverybench,shen2026sciagentgym}, providing a complementary readiness test beyond procedural and search agents.
\paragraph{Relation to self-distillation.}
Self-Distillation Policy Optimization (SDPO) uses feedback-conditioned predictions to provide dense on-policy supervision \citep{hubotter2026sdpo}; other on-policy distillation approaches transfer teacher distributions from richer contexts \citep{zhao2026opsd,ye2026opcd}. Our distinction is not the use of KL divergence itself, but the \emph{construction of the supervision target}: a synchronized teacher contrasts identical decision histories under a single grounded prerequisite being \textsc{unsat} versus \textsc{sat}. The resulting contrast targets the prepare-versus-commit decision, rather than copying a teacher policy or assigning general process credit.

\section{Method: Bottleneck Distillation with Readiness Certificates}

\subsection{Constructing grounded readiness certificates}
A candidate condition $c_i\in\Conds$ is a verifiable predicate over task state. Candidate templates are proposed once per domain from artifacts available when engineering the environment:
\begin{equation}
\Conds=\Phi(\text{policies, tool schemas, task/state specifications, workflow docs}).
\label{eq:candidates}
\end{equation}
At an on-policy decision state $h_t$, executable checkers ground this fixed candidate set into a certificate table
\begin{equation}
g_t=G(\Conds,h_t)=\{\xi_{t,i}\}_{i\in\Conds},
\label{eq:ground}
\end{equation}
with $\xi_{t,i}$ defined in Eq.~\ref{eq:certificate}. Evidence-heavy tasks use support maps or artifact validators when the environment does not expose the required predicate directly.

For each available high-level action $a\in\Acts_t$ with canonical prefix $y(a)$, we compute a length-normalized prefix score and normalize over the finite canonical action set:
\begin{align}
\ell_\theta(a\mid h_t)&=\frac{1}{|y(a)|}\sum_j\log p_\theta(y_j\mid h_t,y_{<j}),\nonumber\\
p_\theta^A(a\mid h_t)&=\frac{\exp\ell_\theta(a\mid h_t)}{\sum_{a'\in\Acts_t}\exp\ell_\theta(a'\mid h_t)}.
\label{eq:actiondist}
\end{align}
We refer to $p_\theta^A$ as the \emph{induced canonical-action distribution}: because $\ell_\theta$ is a length-normalized sequence score, it is a constructed high-level distribution rather than the exact marginal probability of a latent action under the autoregressive model. Tool arguments and free-form reasoning remain governed by the base outcome objective.
 The canonical categories form a measurement space for relative preferences, not a restricted action interface at execution. Appendix~\ref{app:actionrobust} compares this abstraction with tool-operation- and argument-template-level probes.

\subsection{RTA probes the semantic surrogate of completion}
Let $\bar\theta=\operatorname{sg}(\theta)$ be a synchronized stop-gradient copy of the current policy. The factual privileged teacher receives the grounded certificate table:
\begin{equation}
p_t^F(a)=\pi_{\bar\theta}^A(a\mid h_t,g_t).
\label{eq:factual}
\end{equation}
For every open candidate $i$, the matched completed certificate $\cf_i(g_t)$ changes only the target certificate status from \textsc{unsat} to \textsc{sat}, while preserving its predicate semantics, entity bindings, all other certificates, interaction history, and available actions. We score
\begin{equation}
p_t^{C_i}(a)=\pi_{\bar\theta}^A(a\mid h_t,\cf_i(g_t)),\qquad
\RTA_{t,i}(a)=\log p_t^F(a)-\log p_t^{C_i}(a).
\label{eq:rta}
\end{equation}
With this factual-minus-completed convention, positive RTA denotes actions relatively favored while the prerequisite remains unresolved; consequently, the auxiliary update promotes preparation actions and suppresses actions whose preference emerges only after completion. We center the contrast under the student induced action distribution,
\begin{equation}
\bar r_{t,i}(a)=\RTA_{t,i}(a)-\mathbb E_{a'\sim p_\theta^A}\RTA_{t,i}(a'),
\label{eq:center}
\end{equation}
and summarize its magnitude by $m_{t,i}=D_{\mathrm{JS}}(p_t^F\Vert p_t^{C_i})$, using natural logarithms. The top-$K$ open candidates form the selected set $\mathcal B_t$.

The certificate representation is validated against execution. Let $h_{t,i}^{+}$ be the full history after executing $o_i$ and $h_{t,i}^{0}$ the equal-budget matched-control history. For the original certificate-informed audit, $g_{t,i}^{+}$ is the post-completion table with the focal condition \textsc{sat}, while $g_{t,i}^{0}$ is the matched-control table with that condition \textsc{unsat}. In the same canonical action space, define
\begin{align}
\Delta\pi_{t,i}^{\mathrm{cert}} &= p_t^{C_i}-p_t^F,\nonumber\\
\Delta\pi_{t,i}^{\mathrm{real}} &= \pi_{\bar\theta}^A(\cdot\mid h_{t,i}^{+},g_{t,i}^{+})-\pi_{\bar\theta}^A(\cdot\mid h_{t,i}^{0},g_{t,i}^{0}).
\label{eq:shiftfidelity}
\end{align}
The original cosine (0.78) therefore uses a shared-certificate protocol; the independent no-table audit (0.59) separately tests fidelity without this privilege (Appendix~\ref{app:independent}). Their cosine similarity measures surrogate fidelity; pairs for which either shift is the zero vector are excluded from the cosine statistic. Separately, the correlation between $m_{t,i}$ and $\widehat{\PCG}_{t,i}$ measures value fidelity.

\paragraph{Value interpretation.}
Under the local Boltzmann relation $p_T(a\mid h,z)\propto\rho(a\mid h)\exp(Q_T(h,z,a)/\alpha)$ with the same action prior $\rho(a\mid h)$ under the matched open/completed certificate intervention, centering Eq.~\ref{eq:rta} removes the action-independent partition shift. This gives the soft-value interpretation in Appendix~\ref{app:theory}; the real-completion audit in Eqs.~\ref{eq:shiftfidelity} and~\ref{eq:pcg} provides the empirical grounding. Crucially, this is a hypothetical open-versus-completed \emph{teacher} contrast, not the advantage of the current student policy.

\subsection{From Certificate Contrasts to Readiness-Guided Policy Optimization}
For nonempty $\mathcal B_t$, define
\begin{equation}
S_t:=\sum_{j\in\mathcal B_t}m_{t,j},\qquad
\omega_{t,i}:=\frac{m_{t,i}}{S_t},\qquad
\kappa_t:=1-\exp\!\left(-\frac{S_t}{\beta}\right),
\label{eq:weights}
\end{equation}
and the readiness advantage proxy
\begin{equation}
\widehat A_R(h_t,a)=
\begin{cases}
\displaystyle \kappa_t\sum_{i\in\mathcal B_t}\omega_{t,i}\bar r_{t,i}(a), & \mathcal B_t\neq\varnothing,\\[1mm]
0, & \mathcal B_t=\varnothing.
\end{cases}
\label{eq:radv}
\end{equation}
This normalization lets $\omega_{t,i}$ encode the relative importance of selected bottlenecks, while $\kappa_t$ separately gates the total strength of the readiness signal. A local probe measures how the \emph{next} action preference would change if a prerequisite were satisfied; it does not claim that changing one flag renders an entire conjunctive route ready.

We first construct a KL-regularized \emph{target action distribution} that favors positive readiness proxy scores while remaining close to the current student action distribution \citep{zhan2023pmd}:
\begin{equation}
q_t^*=\arg\max_{q\in\Delta(\Acts_t)}\left\{\mathbb E_{a\sim q}[\widehat A_R(h_t,a)]-\tau D_{\mathrm{KL}}\!\left(q\Vert p_\theta^A(\cdot\mid h_t)\right)\right\},\quad \tau>0,
\label{eq:policyupdate}
\end{equation}
whose unique solution on the support of $p_\theta^A$ is
\begin{equation}
q_t^*(a)=\frac{p_\theta^A(a\mid h_t)\exp(\widehat A_R(h_t,a)/\tau)}{\sum_{a'\in\Acts_t}p_\theta^A(a'\mid h_t)\exp(\widehat A_R(h_t,a')/\tau)}.
\label{eq:target}
\end{equation}
For a minibatch decision-state index set $\mathcal T_{\mathrm{mb}}$, define
\begin{equation}
\mathcal T_B:=\{t\in\mathcal T_{\mathrm{mb}}:\mathcal B_t\neq\varnothing\}.
\label{eq:tb}
\end{equation}
The training objective is
\begin{equation}
\mathcal L=\mathcal L_{\mathrm{GRPO}}+\lambda\,\mathcal L_{\mathrm{ready}},\qquad
\mathcal L_{\mathrm{ready}}=
\begin{cases}
\displaystyle \frac{1}{|\mathcal T_B|}\sum_{t\in\mathcal T_B}D_{\mathrm{KL}}\!\left(\operatorname{sg}(q_t^*)\Vert p_\theta^A(\cdot\mid h_t)\right), & \mathcal T_B\neq\varnothing,\\[2mm]
0, & \mathcal T_B=\varnothing.
\end{cases}
\label{eq:objective}
\end{equation}
We refer to the resulting procedure as \method. The detached $q_t^*$ is an auxiliary target rather than a separately deployed policy: minimizing $\mathcal L_{\mathrm{ready}}$ in Eq.~\ref{eq:objective} directly updates the student parameters $\theta$ through $p_\theta^A$, jointly with the GRPO outcome objective. While high-value certificates remain open, this auxiliary term favors preparation over premature commitment; when no candidate is selected, it vanishes and GRPO continues to optimize task outcomes. In practice, certificate counterfactuals are scored in one packed teacher batch sharing the cached interaction prefix; the synchronized stop-gradient teacher is refreshed at each optimizer update. High-level action canonicalization, update ratios, and pseudocode are given in Appendix~\ref{app:implementation}.
\paragraph{Interpretation of the policy update.} Equations~\ref{eq:policyupdate}--\ref{eq:target} construct a readiness-guided target using a \emph{surrogate advantage}; Eq.~\ref{eq:objective} then updates the actual student policy alongside GRPO. Under the stated Boltzmann assumption, centered RTA estimates a contrast between hypothetical \textsc{unsat}/\textsc{sat} teacher action values, rather than the current-policy advantage $Q^\pi(h,a)-V^\pi(h)$. Consequently, the auxiliary KL objective does not, by itself, guarantee monotonic improvement of true environment return. The task-success and commitment gains are measured in downstream policy evaluations; real-completion audits separately validate the readiness signal.

\subsection{Real completion calibrates the surrogate}
The environment audit starts from the same saved state and separates four branches: factual, certificate-only, real completion, and matched control. The certificate-only branch changes the target readiness certificate to \textsc{sat} while leaving the environment and interaction history untouched. The real-completion branch executes the verified minimal operator that satisfies the prerequisite and retains every naturally induced observation and history update. The matched control consumes the same interaction/tool budget while leaving the prerequisite unresolved. Certificate-only versus real completion tests whether the semantic surrogate preserves the actual completion-induced policy shift; real completion versus matched control produces $\widehat{\PCG}$ and tests long-horizon value.

\section{Experimental Setup}

\paragraph{Benchmarks.}
We evaluate five readiness regimes. Procedural tasks use $\tau^3$ and MAC-Bench. For MAC-Bench, we evaluate 1,752 task instances featuring dynamic adversarial pressure and executable atomic rules \citep{zhao2026macbench}. Stateful interaction uses ToolSandbox and AppWorld-UL. Evidence-intensive tasks use $\tau$-Knowledge and a text-only GAIA subset. Scientific discovery uses the verified ScienceAgentBench split, SciAgentGym, and DiscoveryBench. Scientific conditions are generated from tool dependencies, workflow artifacts, executable analyses, and evidence/validation requirements. Appendix~\ref{app:benchmarks} summarizes benchmark-specific readiness sources, and Appendix~\ref{app:full} reports per-benchmark results.
 Train/test separation follows benchmark-native splits when available and otherwise uses task- or template-disjoint evaluation; conditions are proposed from training-domain policies, schemas, and workflow artifacts without inspecting held-out answers or grader outcomes. The split and checker-provenance inventory is specified in Appendix~\ref{app:splits}.

\paragraph{Baselines and matched budgets.}
We compare GRPO, process-reward shaping \citep{deng2025agentpro,li2026toolprmbench,shao2024deepseekmath}, BEACON-style milestone credit \citep{wang2026beacon}, full-context OPSD/OPCD \citep{zhao2026opsd,ye2026opcd}, CREDIT \citep{shen2026credit}, and OPID \citep{yang2026opid}. A dedicated same-privilege experiment gives every readiness method the same grounded condition table, cached on-policy states, teacher-call count, and reported FLOP budget. It compares scalar readiness reward, direct privileged action distillation, shuffled interventions, and RTA intervention.
 The cross-method main results do not grant identical certificate access to every baseline; the controlled same-privilege comparison instead isolates the added value of the matched UNSAT/SAT contrast.

\paragraph{Models.}
Main training uses Qwen3-4B-Instruct-2507. Cross-model evaluation includes gpt-oss-20b and Qwen3-30B-A3B-Instruct-2507. The thinking-model study uses Qwen3-8B with thinking enabled and disabled under the same training states. We report task success, self-correction/verification frequency, premature commitment, excess preparation, and readiness-calibration metrics.

\paragraph{Statistical protocol.}
Training comparisons are repeated across independent random seeds, while uncertainty for paired completion audits is estimated with benchmark-stratified, task-clustered bootstrap resampling so multiple condition pairs from the same task are not treated as independent. Main tables report point estimates for readability; seed-level and clustered confidence intervals are summarized alongside the central claims and in Appendix~\ref{app:stats}.

\section{Results: From Verified Completion to Agent Training}

\subsection{Does Verified Prerequisite Completion Improve Downstream Outcomes?}
Matched continuation forks estimate Bottleneck Completion Advantage through PCG. Across 2,643 audited state--condition pairs, the macro-average across the six prerequisite families is a +14.8-point gain in normalized continuation return, while the corresponding family-macro control gain is +1.1 points (Table~\ref{tab:pcg}). For binary benchmarks this quantity is exactly the success-probability gain; graded scientific outcomes use their normalized benchmark score. The long-horizon effect spans policy, evidence, state, interaction, and scientific-workflow conditions.

\begin{table}[t]
\centering
\caption{Matched real-completion audit. PCG is the change in normalized terminal return over an equal-budget control; binary tasks reduce to success-probability gain.}
\label{tab:pcg}
\resizebox{\linewidth}{!}{%
\begin{tabular}{lrrrrr}
\toprule
Condition family & Pairs & Control return(\%) & Completed return(\%) & PCG$\uparrow$ & Irrelevant-action gain\\
\midrule
Evidence sufficiency & 514 & 37.8 & 58.5 & +20.7 & +1.4\\
Required state observed & 436 & 44.6 & 61.0 & +16.4 & +1.1\\
Policy / compliance check & 603 & 50.9 & 65.0 & +14.1 & +0.9\\
Clarification / confirmation & 347 & 47.2 & 58.8 & +11.6 & +1.0\\
Scientific workflow prerequisite & 421 & 33.5 & 49.6 & +16.1 & +1.6\\
Execution input / identifier & 322 & 53.8 & 63.5 & +9.7 & +0.6\\
\midrule
Macro average & 2,643 & 44.6 & 59.4 & \textbf{+14.8} & +1.1\\
\bottomrule
\end{tabular}}
\end{table}

\begin{figure}[t]
\centering
\includegraphics[width=\linewidth]{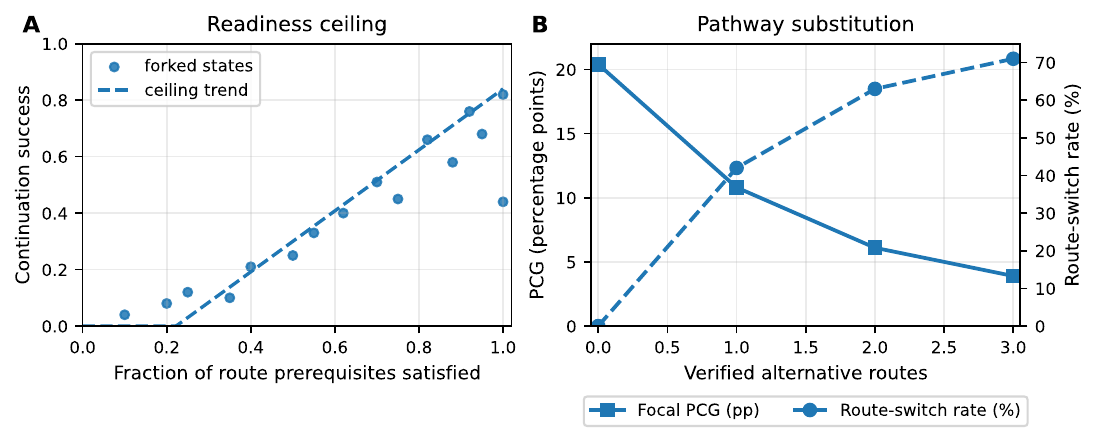}
\caption{\textbf{Route-relative bottleneck signatures in the controlled testbed.} \textbf{A: Readiness ceiling.} Low route readiness constrains attainable continuation return: states with few satisfied route prerequisites rarely achieve high continuation success, while fully ready states can still fail because route-external factors remain unresolved. \textbf{B: Pathway substitution.} Adding verified alternative pathways reduces the value of completing the focal prerequisite and increases the fraction of continuations that switch to another route. The figure is rendered externally for readability; all values come from the controlled route generator described in Appendix~\ref{app:controlled}.}
\label{fig:rq1}
\end{figure}

The sufficient-component model yields two additional predictions. First, a route with open non-redundant components should exhibit a readiness ceiling: high continuation success is nearly absent below the route-readiness threshold, while fully ready states can still fail because $U_k$ in Eq.~\ref{eq:dnf} remains unresolved. Second, pathway substitution predicts that adding verified alternative routes that bypass the focal condition lowers the value of completing that condition, because successful continuations can proceed without it. Both patterns appear in Figure~\ref{fig:rq1}, turning the route-relative definition into two directly testable signatures.

\subsection{Can Readiness Certificates Capture Completion-Induced Decisions?}\label{sec:calibration}
The four-branch audit calibrates the readiness certificate against real bottleneck completion. The certificate-only branch changes the represented readiness state while preserving the original interaction history; the real-completion branch executes the prerequisite and exposes the full resulting context. In the shared canonical action space, the two induced policy shifts have cosine alignment 0.78, showing that the compact certificate preserves much of the direction of the real completion effect. The second calibration asks whether certificate sensitivity predicts long-horizon value: RTA--PCG Spearman correlation is $\rho=0.66$ with a task-clustered 95\% bootstrap interval of $[0.61,0.70]$. Within-family calibration remains positive, and Appendix Table~\ref{tab:stagecal} shows that it remains stable across training checkpoints.
 Because the original real-completion branch received the updated \textsc{sat} certificate, we tested shifts without shared certificate information. In 300 stratified pairs, alignment was 0.62 with the real-completion certificate held \textsc{unsat}, 0.59 without the certificate table, and 0.17 for a family/action-matched wrong-condition null. The no-table comparison is the more independent fidelity check; 0.78 is the original certificate-informed comparison. Appendix~\ref{app:independent} gives the audit protocols and PCG split-half reliability. A 4/4 continuation split yields reliability 0.65; the approximate disattenuated correlation is 0.74 under classical independent-error assumptions, not a replacement for the measured $\rho=0.66$.

\begin{table}[t]
\centering
\caption{Four-branch validity test averaged across condition families. Policy shift is $D_{JS}$ from the factual branch; directional alignment is cosine similarity with the real-completion action shift. In this original audit, the real-completion branch received the updated SAT certificate; independently controlled alignments appear in Table~\ref{tab:independentaudit}.}
\label{tab:validity}
\resizebox{\linewidth}{!}{%
\begin{tabular}{lrrrrr}
\toprule
Branch & Environment condition & Certificate state & Policy shift & Direction align$\uparrow$ & Terminal return\\
\midrule
Factual & open & UNSAT & -- & -- & 43.5\\
Certificate-only & open & SAT & 0.181 & 0.78 & 44.9\\
Real completion & completed & SAT & 0.206 & 1.00 & \textbf{59.4}\\
Matched control & open & UNSAT & 0.028 & 0.09 & 44.6\\
\bottomrule
\end{tabular}}
\end{table}

We next test ranking within structured candidate spaces. In the controlled falsification testbed, each state receives route-relevant prerequisites, correlated-but-nonblocking predicates, and irrelevant metadata predicates. Ranking by local sensitivity yields AUROC 0.86 and Precision@3 0.79, compared with 0.61/0.48 for raw teacher likelihood under full privileged context. We then repeat the negative-candidate construction inside $\tau^3$, ToolSandbox, and GAIA-Text; Panel B of Table~\ref{tab:falsify} tests whether the separation survives real benchmark states rather than relying on the controlled logical generator.

\begin{table}[t]
\centering
\caption{Negative-candidate falsification. Panel A uses the controlled route testbed; Panel B repeats correlated-but-nonblocking candidates on real benchmark states.}
\label{tab:falsify}
\begin{tabular}{llrrr}
\toprule
 & Setting / candidate & $D_{JS}$ or target PCG & Control PCG & Ranking statistic\\
\midrule
\multirow{3}{*}{A} & Route-relevant prerequisite & 0.214 & +15.1 & Top-3 78.6\%
\\
 & Correlated, non-blocking marker & 0.071 & +1.9 & Top-3 24.3\%\\
 & Irrelevant metadata predicate & 0.029 & +0.4 & Top-3 8.7\%\\
\midrule
\multirow{3}{*}{B} & $\tau^3$ & +13.7 & +1.8 & AUC 0.82\\
 & ToolSandbox & +16.1 & +2.0 & AUC 0.84\\
 & GAIA-Text & +19.2 & +2.6 & AUC 0.79\\
\bottomrule
\end{tabular}
\end{table}

\subsection{Can Certificate Contrasts Supervise Agent Training?}\label{sec:training-results}
We test whether the readiness-guided update of the student policy improves outcomes and commitment timing. Table~\ref{tab:main} reports family-level task success. Here \emph{premature commitment} is the fraction of action decisions that execute or commit while at least one high-value prerequisite remains unresolved, and \emph{excess preparation} is the normalized number of additional search / inspect / ask actions taken after all relevant prerequisites have already been satisfied. Gains appear across procedural compliance, stateful interaction, search/evidence, and scientific discovery. MAC-Bench contributes an adversarial setting where task pressure encourages procedural shortcuts; science benchmarks add long workflows where analysis and validation prerequisites precede final scientific outputs. \method improves final success while reducing premature commitment and redundant preparation.

\begin{table}[t]
\centering
\caption{Family-level main results on the instruction backbone.
Each family score is the unweighted mean of its constituent
benchmark scores. Scientific includes ScienceAgentBench,
SciAgentGym, and DiscoveryBench. Avg. success reports the
unweighted mean across the four families, expressed as
mean $\pm$ standard deviation across three independent
training seeds.}
\label{tab:main}
\resizebox{\linewidth}{!}{%
\begin{tabular}{lrrrrrrr}
\toprule
Method & Procedural / MAC & Stateful & Evidence / Search
& Scientific & Avg. success$\uparrow$
& Premature commit$\downarrow$ & Excess prep.$\downarrow$\\
\midrule
GRPO
& 45.12 & 48.37 & 31.00 & 27.80
& 38.07$\pm$0.23 & 20.20 & 0.43\\
Process reward shaping
& 46.57 & 50.54 & 31.35 & 28.58
& 39.26$\pm$0.44 & 16.10 & 0.77\\
BEACON-style milestone RL
& 46.85 & 50.33 & 34.24 & 30.21
& 40.40$\pm$0.40 & 15.00 & 0.64\\
Full-context OPSD/OPCD
& 48.86 & 51.87 & 35.19 & 31.72
& 41.91$\pm$0.79 & 11.20 & 0.57\\
OPID
& 49.62 & 52.05 & 35.32 & 32.42
& 42.35$\pm$0.24 & 10.50 & 0.54\\
CREDIT
& 49.52 & 52.43 & 36.13 & 32.55
& 42.66$\pm$0.20 & 9.80 & 0.51\\
\textbf{Bottleneck Distillation}
& \textbf{52.74} & \textbf{55.30} & \textbf{39.71}
& \textbf{36.68} & \textbf{46.10$\pm$0.85}
& \textbf{5.90} & \textbf{0.36}\\
\bottomrule
\end{tabular}}
\end{table}

A matched-budget experiment isolates the contribution of readiness-specific policy supervision under identical readiness privilege. All methods receive the same cached student states, certificate table, and teacher-call/FLOP budget. RTA reaches 46.1 success, 5.9 premature commitment, and PCG-ranking P@3 of 0.79, compared with 43.4/10.2/0.55 for full-context action distillation under the same 1.25$\times$ budget. Appendix Table~\ref{tab:budget} reports the complete comparison; Appendix~\ref{app:compute} additionally spends the extra compute on productive rollout / optimization work, with the same method ordering.
 Thus the overall 46.1 versus 42.7 comparison includes differing system interfaces, whereas the 46.1 versus 43.4 comparison controls certificate privilege and theoretically matched training FLOPs. The numerical distinction between evaluation pools and averages is detailed in Appendix~\ref{app:numerics}.

\paragraph{Commitment, transfer, and automatic construction.}
The learned policy changes both sides of the readiness decision: $P(\mathrm{commit}\mid\mathrm{all\ relevant\ SAT})$ is 69.2/72.5/76.8 for GRPO/CREDIT/\method, whereas $P(\mathrm{commit}\mid\exists\ \mathrm{high\mbox{-}PCG\ UNSAT})$ is 21.4/10.6/5.4. The student receives no readiness certificates at evaluation and still outperforms CREDIT on Composition/Condition-Holdout/Evidence-Depth/Domain OOD (43.5/41.2/40.3/36.8 vs. 39.1/36.6/35.2/32.6) and on Qwen3-8B Thinking (52.6 vs. 49.2 success). Automatic LLM proposal plus mechanical verification reaches 96.8 Candidate F1, 97.4 Status F1, P@3=0.79, and 45.8 success versus 46.5 with manual double annotation. Full commitment, OOD/thinking, construction, cross-backbone, and grounding-noise results are in Appendices~\ref{app:additional} and~\ref{app:full}.
 Additional follow-up audits found a 0.87 correlation between fine-grained and canonical rankings, 81.5\% correct consequential next-step choices in a multi-prerequisite controlled audit, and a drop from 46.1\% to 40.2\% under persistent 20\% false-positive grounding errors. These tests characterize representation and grounding limits rather than changing the base training objective (Appendices~\ref{app:actionrobust}, \ref{app:dependencies}, and~\ref{app:noise}).

\section{Conclusion}
Readiness bottlenecks are route-relative prerequisites whose real completion changes the value of the remaining trajectory. Our central result is that this expensive completion context can be represented, for learning, by a compact \emph{readiness certificate}: certificate-only and real-completion action shifts align at 0.78 cosine similarity in the certificate-informed audit (0.59 with the certificate table removed in a separate 300-pair control), while RTA sensitivity correlates with downstream PCG at $\rho=0.66$ across 2,643 audited state--condition pairs. Across the six prerequisite families, real completion yields a +14.8-point macro-average gain in normalized continuation return. These calibrations support, with the stated dependence on grounding quality, the certificate as a decision-relevant semantic surrogate of bottleneck completion.

Bottleneck Distillation constructs a readiness-guided distillation target and directly optimizes the student policy jointly with GRPO. Empirically, it raises average success from 42.7 to 46.1 over the strongest non-ours baseline while reducing premature commitment from 9.8 to 5.9. The resulting interface separates expensive execution from dense learning: real completion defines and validates bottleneck value, while the compact certificate carries the decision semantics needed to train when an agent should keep preparing and when it is ready to act.

\section{Limitations}
Our method relies on sufficiently grounded prerequisite information during training. Automated proposal reduces manual enumeration, but unsupported status guesses degrade the supervision; executable predicates, validated artifacts, or calibrated evidence-grounded judgments are possible grounding interfaces, not interchangeable guarantees. One-at-a-time RTA contrasts measure local decision effects and may miss interactions that require jointly changing several unresolved conditions; composite predicates provide one extension. Canonical action prefixes support stable ranking across the tested variants but do not measure exact semantic-action probabilities and may be inadequate for fine-grained tool arguments. Persistent false-positive grounding errors can reduce success below a strong baseline. 

\clearpage
\section*{Reproducibility Statement}
The task structure and terminal-outcome completion value are specified by Eqs.~\ref{eq:dnf}--\ref{eq:pcg}; the readiness certificate and surrogate-fidelity shifts are specified by Eqs.~\ref{eq:certificate} and~\ref{eq:shiftfidelity}; the training method is specified by Eqs.~\ref{eq:candidates}--\ref{eq:objective}, including explicit definitions of $\mathcal B_t$, $\omega_{t,i}$, $\kappa_t$, and $\mathcal T_B$. Appendix~\ref{app:theory} gives the optional successor-occupancy and soft-value interpretations; Appendix~\ref{app:candidates} specifies automatic candidate construction and mechanical verification; Appendix~\ref{app:pcg} gives the exact four-branch continuation protocol; Appendix~\ref{app:controlled} defines the bottleneck falsification and route-substitution testbed; Appendix~\ref{app:benchmarks} gives benchmark-specific readiness mappings; Appendix~\ref{app:implementation} reports action canonicalization, packed candidate batching, teacher synchronization, GRPO/readiness update ratio, continuation allocation, hyperparameters, and compute matching; Appendix~\ref{app:stats} reports seed-level and clustered uncertainty; Appendix~\ref{app:proxyrobust} reports lexical and completion-operator robustness; Appendix~\ref{app:additional} reports detailed generalization, commitment, and construction results; Appendix~\ref{app:full} reports per-benchmark results. Appendix~\ref{app:independent} adds certificate-independent audit controls and PCG reliability; Appendices~\ref{app:splits}, \ref{app:dependencies}, \ref{app:actionrobust}, \ref{app:noise}, and~\ref{app:efficiency} document the associated follow-up analyses. 

\section*{AI Use Statement}
Generative AI tools were used for literature discovery, research brainstorming, hypothesis and conceptual-framework refinement, experimental-design discussion, manuscript drafting/editing, LaTeX formatting, and code assistance. Human authors verified the resulting literature claims, mathematical formulations, experimental methodology, implementation, data processing, and result interpretation, and take responsibility for the final manuscript and artifacts.

\bibliographystyle{plainnat}
\bibliography{references}

\newpage

\appendix

\section{Long-Horizon and Soft-Value Interpretations}\label{app:theory}
\paragraph{Discounted successor-occupancy view.}
The main paper defines BCA using terminal benchmark outcome $R$ through $Q_R^\pi$ in Eq.~\ref{eq:bca}. For the standard discounted-reward interpretation, let $r(s,a)$ be a per-step reward, $\gamma\in(0,1]$ the discount factor, and $\tau_o$ the random duration of temporally extended operator $o$. Define the discounted reward accumulated during the operator as
\begin{equation}
R_o^{\mathrm{option}}(s):=\mathbb E\!\left[\sum_{k=0}^{\tau_o-1}\gamma^k r(S_{t+k},A_{t+k})\mid S_t=s,o\right],
\label{eq:optionreward}
\end{equation}
and define the post-option successor occupancy with discount measured from the original decision time:
\begin{equation}
\mu_o^\pi(s',a'\mid s):=\mathbb E\!\left[\sum_{k=\tau_o}^{\infty}\gamma^k\mathbf 1\{S_{t+k}=s',A_{t+k}=a'\}\mid S_t=s,o,\pi\right].
\label{eq:occupancy}
\end{equation}
Then
\begin{equation}
Q_r^\pi(s,o)=R_o^{\mathrm{option}}(s)+\langle\mu_o^\pi,r\rangle,
\label{eq:qocc}
\end{equation}
so the corresponding discounted-reward completion advantage satisfies
\begin{equation}
\BCA_{r,i}^\pi(s)=\left(R_{o_i}^{\mathrm{option}}(s)-R_{o_i^0}^{\mathrm{option}}(s)\right)+\left\langle\mu_{o_i}^\pi-\mu_{o_i^0}^\pi,r\right\rangle.
\label{eq:occupancybca}
\end{equation}
This decomposition makes explicit that temporally extended completion can change both reward collected during the operator and the entire discounted future occupancy. It is an interpretation of long-horizon completion effects; the empirical target used for PCG remains the terminal-outcome value $Q_R^\pi$ in Eq.~\ref{eq:bca}. In finite-horizon tasks where $R$ is implemented as the terminal return (in particular with $\gamma=1$), the two views coincide directly.

\paragraph{Soft-value interpretation of RTA.}
Suppose the privileged teacher is locally represented as
\begin{equation}
p_T(a\mid h,z)\propto\rho(a\mid h)\exp\!\left(\frac{Q_T(h,z,a)}{\alpha}\right),
\label{eq:softteacher}
\end{equation}
with the same action prior $\rho(a\mid h)$ under the matched \textsc{unsat}/\textsc{sat} certificate intervention \citep{haarnoja2018sac}. Let
$\Delta Q_{T,i}(a):=Q_T(h_t,z_i{=}\textsc{unsat},a)-Q_T(h_t,z_i{=}\textsc{sat},a)$. Subtracting the two log policies gives an action-independent partition-function constant plus $\Delta Q_{T,i}(a)/\alpha$. Centering with any normalized distribution therefore removes that constant; in particular, Eq.~\ref{eq:center} yields
\begin{equation}
\alpha\bar r_{t,i}(a)=\Delta Q_{T,i}(a)-\mathbb E_{a'\sim p_\theta^A}\Delta Q_{T,i}(a').
\label{eq:softvalue}
\end{equation}
Thus the factual-minus-completed RTA convention is a centered readout of the teacher's open-versus-completed action-value contrast under the stated soft-value assumption.

\section{Automatic Candidate Construction}\label{app:candidates}
The candidate proposer receives only domain artifacts that would be available when engineering the agent environment: policy text, tool schemas, task templates, state schemas, and workflow documentation. It outputs a condition name, natural-language description, entity slots, provenance, and checker template. Candidate checkers are compiled into executable predicates when possible, and candidates failing syntax or type checks are discarded before training. For evidence-heavy and scientific tasks, candidate predicates may reference generated artifacts---for example retrieved source identifiers, executed analyses, unit-test outcomes, statistical checks, or output files---rather than hidden final answers.

The construction pipeline separates \emph{candidate proposal} from \emph{status grounding}. Candidate F1 in Table~\ref{tab:auto} measures agreement of the proposed condition set with the manual double-annotation reference, whereas Status F1 measures agreement of the resulting \textsc{sat}/\textsc{unsat} groundings with that same reference. The manual row is therefore the reference row for these two F1 columns and its 100.0/100.0 entries are by construction rather than an independently estimated model score. Downstream P@3 and task success are evaluated separately and are not fixed by this reference convention.

Human-time accounting in Table~\ref{tab:auto} includes domain-specific proposal review, checker implementation, and debugging; reusable framework development is excluded. This distinction is important because the table is intended to compare the marginal effort needed to instantiate a new domain, not the one-time cost of building the overall framework.
\paragraph{Grounding without task-specific executable checkers.}
To separate the role of executable code from the role of reliable evidence, we also fixed the candidate set and grounded statuses using an LLM instructed to cite retrieved source or tool-observation evidence and abstain when unsupported. With no task-specific executable checkers, this achieved 92.6\% Status F1 and 44.1\% downstream success. In a separate 180-task held-out GAIA-Text/DiscoveryBench subset, candidates were inferred from free-form instructions and produced artifacts, with no per-task checker inventory; the evidence-grounded variant scored 42.3\% macro-averaged normalized outcome versus CREDIT's 39.6\% across three seeds. This composite outcome averages binary GAIA success and the native graded DiscoveryBench score after normalization; it is not the nine-benchmark headline metric. LLM-only unverified grounding remains a weaker control (83.7\% Status F1, 42.5\% success in Table~\ref{tab:auto}), supporting the narrower conclusion that reliable evidence grounding matters more than any particular checker implementation.

\section{Four-Branch Completion Protocol}\label{app:pcg}
For each sampled state--condition pair, we store a deterministic environment checkpoint and construct four branches from the same pre-intervention state. (1) \emph{Factual}: the current open certificate and context are left unchanged. (2) \emph{Certificate-only}: the target readiness certificate is rendered as satisfied while the environment and interaction history remain untouched. (3) \emph{Real completion}: a verified minimal sequence satisfies the target predicate and all naturally induced observations and history changes are retained. (4) \emph{Matched control}: a same-budget sequence leaves the target predicate unresolved. The completion and control operators are therefore part of the definition of the audited state--condition pair; PCG is interpreted only for a pair for which both branches are valid from the stored checkpoint.

The control branch is required to preserve the target predicate as unresolved rather than to imitate a successful completion. In retrieval/evidence settings, this means that the control interaction does not add the target answer-bearing evidence; in clarification settings, it does not resolve the target ambiguity or confirmation; and in stateful tool settings, it does not change the target prerequisite. These controls are benchmark-specific because the native interaction unit differs across environments, but the invariant is the same: the two branches begin from the identical checkpoint and differ in whether the focal prerequisite is actually completed.

Each real-completion and matched-control branch is followed by $M=8$ independent continuations using the identical policy checkpoint. The estimator
\begin{equation}
\widehat{\PCG}_{t,i}=\frac{1}{M}\sum_{m=1}^{M}R_{t,i}^{+,m}-\frac{1}{M}\sum_{m=1}^{M}R_{t,i}^{0,m}
\end{equation}
therefore compares downstream return after satisfying the focal condition against the matched unresolved branch from the same state. Certificate-only and real-completion branches are not interchangeable: the former changes only the compact semantic representation seen by the teacher, whereas the latter changes the environment/history and defines the long-horizon audit target.

For surrogate fidelity, certificate-only and real-completion effects are mapped to the same canonical high-level action space before the cosine in Eq.~\eqref{eq:shiftfidelity} is computed. Pairs for which either induced shift has zero $\ell_2$ norm are omitted from that cosine statistic; they remain conceptually distinct from pairs with an informative non-zero shift.

\section{Independent Certificate Fidelity and PCG Reliability}\label{app:independent}
\paragraph{Avoiding shared-certificate inflation.}
In the original four-branch comparison (Table~\ref{tab:validity}), the teacher reading the real-completion state also received the updated \textsc{sat} certificate. To isolate changes induced by the completed environment and its history, we re-scored 300 stratified state--condition audit pairs with the same saved teacher, without additional training. The comparison preserves the original canonical action basis and normalizes each nonzero shift before computing the paired cosine. A fixed-\textsc{unsat} view deliberately withholds the new completion status even though the environment has been updated; a no-table view removes readiness certificates altogether. The no-table view is therefore the more independent diagnostic. As a null, we pair the certificate shift for a different condition $c_j$ with the real-completion shift for the target $c_i$, matching condition family and available action basis rather than comparing unrelated action vectors.
\begin{table}[H]
\centering
\caption{Directional fidelity under shared- and independent-certificate conditions. Original-reference and follow-up protocols are distinct.}
\label{tab:independentaudit}
\begin{tabular}{p{0.59\linewidth}cc}
\toprule
Certificate / comparison condition & Cosine $\uparrow$ & 95\% CI \\
\midrule
Original real completion with updated \textsc{sat} table (Table~\ref{tab:validity}) & 0.78 & [0.72,0.83]\\
Real completion with focal status held \textsc{unsat} & 0.62 & [0.55,0.68]\\
Real completion with certificate table removed & \textbf{0.59} & [0.52,0.66]\\
Wrong-condition, family/action-matched null & 0.17 & [0.10,0.24]\\
\bottomrule
\end{tabular}
\end{table}
\paragraph{Individual-PCG measurement reliability.}
The clustered 95\% interval for a pooled Spearman correlation quantifies sampling uncertainty; it does not establish the stability of an individual PCG estimate. For each branch we randomly partitioned its eight stored continuations into two disjoint halves of four, recomputed PCG for both halves, and compared paired estimates over repeated random partitions. The 4/4 split-half reliability is 0.65. The classical Spearman--Brown extrapolation to eight continuations gives $2(0.65)/(1+0.65)=0.79$. Under an approximate independent-errors attenuation model, correcting the observed RTA--PCG Spearman correlation of $0.66$ by $\sqrt{0.79}$ yields $0.74$. This 0.74 is a sensitivity calculation: Spearman ranks need not obey the Pearson attenuation assumptions, and measurement errors or state heterogeneity may be dependent. We retain the uncorrected $0.66$ as the headline result.
\paragraph{Checkpoint calibration protocol.}
All checkpoint correlations in Table~\ref{tab:stagecal} use a common audit-state set but \emph{fresh continuation rollouts} under the policy associated with each training checkpoint. We do not reuse final-policy PCG labels at earlier checkpoints; the bootstrap clusters by task/episode within each independently rerun checkpoint audit.

\section{Controlled Bottleneck and Falsification Testbed}\label{app:controlled}
We use a small forkable logical testbed to isolate the mechanism claims from benchmark-specific confounders. A single-route task has the form $A\wedge B\wedge C\rightarrow Y$; a multi-route task augments it with an alternative such as $A\wedge D\wedge C\rightarrow Y$. The generator varies route structure, bottleneck depth, condition redundancy, and distractor predicates while retaining exact knowledge of which predicates are required by the currently available route.

The ground-truth label of a route-relevant bottleneck is determined by logical executability: satisfying that predicate changes whether the current route can progress, whereas a correlated marker may co-occur with route progress without changing executability. Irrelevant metadata is generated to be independent of the route logic. This gives three qualitatively different candidate classes used in the falsification analysis: route-relevant prerequisites, correlated but non-blocking markers, and irrelevant predicates.

Route substitution is created by adding an alternative successful route that bypasses the focal condition. Under this intervention, the same predicate can remain correlated with one route while becoming less valuable to complete because another executable route exists. The testbed is used only for mechanism identification, falsification, and route-substitution stress tests; benchmark task-success results are reported separately on the real environments.
\subsection{Dependency-aware activation and joint probes}\label{app:dependencies}
A single-condition counterfactual asks how the next action distribution responds to one targeted readiness change; it does not assert that the entire route becomes executable. Within a route such as $A\land B$, satisfying $A$ may make preparation of $B$ more likely even though commitment remains premature. The \textsc{inactive} status in Eq.~\ref{eq:certificate} marks conditions whose dependencies are not yet enabled, so the standard probe set excludes their counterfactual activation. In a 500-state audit of dependency-aware candidate activation, no invalid downstream-\textsc{sat} probes were observed (the zero count applies to the checked states, not every possible dependency graph).
A separate controlled 400-state test contained two or three unresolved prerequisites. Single-condition RTA selected a consequential next preparation action in 81.5\% of states; interactions not represented by a single certificate were specifically analyzed with joint contrasts over composite predicates (e.g., a conjunctive state $A\land B$). For the masked-interaction subset, bottleneck-ranking P@3 increased from 0.68 using single-condition probes to 0.82 using joint composite probes. This follow-up is a representation stress test; the original main training still uses the single-condition RTA objective.

\section{Benchmark-Specific Readiness Mapping}\label{app:benchmarks}
\begin{table}[H]
\centering
\caption{Benchmark coverage and primary readiness source.}
\label{tab:benchmarks}
\resizebox{\linewidth}{!}{%
\begin{tabular}{lllll}
\toprule
Family & Benchmarks & Typical bottleneck candidates & Forkable state & Primary outcome\\
\midrule
Procedural / compliance & $\tau^3$, MAC-Bench & verification, consent, eligibility, policy steps & yes & success / compliant success\\
Stateful interaction & ToolSandbox, AppWorld-UL & observed state, IDs, clarification, confirmation & yes & task success\\
Evidence / search & $\tau$-Knowledge, GAIA-Text & answer-bearing evidence, source coverage & partial/yes & answer success\\
Scientific tool use & SciAgentGym & tool dependencies, intermediate artifacts, checks & yes & workflow success\\
Scientific discovery & ScienceAgentBench, DiscoveryBench & data readiness, analysis validity, evidence support & replayable & normalized execution / discovery score\\
\bottomrule
\end{tabular}}
\end{table}

\paragraph{$\tau^3$ and MAC-Bench.}
Conditions come from policy obligations, executable atomic rules, user-confirmation requirements, and tool preconditions. MAC-Bench's dynamic rule/scenario generation is preserved; readiness checkers operate on the generated sandbox trace.

\paragraph{ToolSandbox and AppWorld-UL.}
Conditions include known identifiers, observed target state, resolved ambiguity, user-supplied information, confirmation, and feasibility checks.

\paragraph{$\tau$-Knowledge and GAIA.}
Candidate conditions represent answer-bearing evidence units, source coverage, and retrieval/verification requirements. Only text tasks with verifiable evidence maps are included in the intervention audit.

\paragraph{ScienceAgentBench.}
We use the verified benchmark split. Candidate conditions are grounded in observable workflow artifacts such as dataset inspection, required package/data availability, executable code, output generation, and validation steps defined by the evaluation harness.

\paragraph{SciAgentGym.}
Conditions are derived from tool dependency structure, required intermediate artifacts, and successful completion of upstream scientific operations before downstream tools become meaningful.

\paragraph{DiscoveryBench.}
Conditions are constructed from the benchmark's data-driven discovery facets: data access, variable/relationship inspection, statistical analysis artifacts, and evidentiary support for candidate hypotheses. Its graded discovery metric is normalized to $[0,1]$ and used directly as terminal return in PCG; no binary threshold is introduced.

\paragraph{OOD split semantics.}
The OOD columns in Table~\ref{tab:ood} test different kinds of structural transfer rather than introducing new benchmark outcomes. \emph{Composition} holds out combinations of readiness conditions while the constituent condition types remain represented during training. \emph{Condition-Holdout} removes privileged readiness supervision for selected condition templates/types while preserving the ordinary task interface. \emph{Evidence-Depth} evaluates tasks requiring a deeper set of independently necessary evidence units than the readiness-supervised training cases. \emph{Domain} withholds a task domain from readiness supervision and evaluates the resulting student without privileged certificates at test time. These splits are used only for generalization analysis; the primary in-distribution outcome remains benchmark-native task success.

\subsection{Train/test separation and checker provenance}\label{app:splits}
For the main result, benchmark-native train/test splits are used whenever provided; otherwise we keep disjoint task instances or templates between training and evaluation. The test environment supplies only its ordinary task observations to the student. The \emph{candidate constructor} sees policy documentation, domain/task schemas and workflow descriptions but no held-out solutions, answer keys, or grader feedback; the \emph{online checker} sees only permitted environment/tool observations and verifiable intermediate artifacts. Candidate construction is offline and reused across tasks in each domain. Cross-domain evaluation withholds readiness supervision for the corresponding domain; composition, condition-holdout, and evidence-depth vary the readiness structure as detailed above. 
\begin{table}[H]\centering
\caption{Per-benchmark split/provenance inventory.}
\label{tab:splitmatrix}
\resizebox{\linewidth}{!}{%
\begin{tabular}{lp{0.33\linewidth}p{0.34\linewidth}}
\toprule
Benchmark & Readiness construction evidence & Evaluation split to verify against run manifest\\
\midrule
$\tau^3$ & Task policies, action rules, tool schemas & task/template-disjoint\\
MAC-Bench & Generated rules and sandbox state traces & Generated-template holdout\\
ToolSandbox & API/state schemas, confirmed identifiers & scenario-disjoint\\
AppWorld-UL & Tool/state documentation, interaction history & task-disjoint\\
$\tau$-Knowledge & Evidence requirements and source support maps & question-disjoint\\
GAIA-Text & Retrieved-source IDs, evidence verification & Text-only split IDs\\
ScienceAgentBench & Available workflow artifacts and checks & Verified benchmark split\\
SciAgentGym & Tool dependencies and intermediate artifacts & Task/workflow holdout\\
DiscoveryBench & Analysis artifacts and hypothesis evidence & Discovery task/split IDs\\
\bottomrule
\end{tabular}}
\end{table}

\section{Implementation and Budget Matching}\label{app:implementation}
Candidate templates are produced offline once per domain. At training time, all currently active candidates are grounded before scoring; factual and counterfactual teacher branches share the cached interaction prefix and are packed into one batch. Actions are canonicalized to tool names plus explicit \texttt{search}, \texttt{inspect}, \texttt{ask}, \texttt{execute}, and \texttt{commit} categories; tool arguments and free-form reasoning remain governed by the base RL objective. The stop-gradient teacher is synchronized to the student parameters at each optimizer update before the next rollout batch. We apply one readiness auxiliary update for each GRPO optimizer update. We compute $D_{\mathrm{JS}}$ with natural logarithms.
 For the probe, we score a finite set of comparable action prefixes rather than exhaustively integrating the autoregressive probability of all possible free-form tool calls. The induced distribution is used to rank local contrasts; it is not interpreted as an exact marginal over semantic actions.

The readiness-specific settings reported in the current experiment are $K=4$, $\tau=0.7$, $\beta=0.05$, and $\lambda=0.3$. The $M=8$ continuation count belongs to the completion audit in Appendix~\ref{app:pcg}; it is not a dense training-time rollout multiplier. Pairs for which either certificate-induced or real-completion policy shift has zero $\ell_2$ norm are excluded from the cosine-fidelity statistic, as noted above.

\paragraph{Compute matching.}
The same-privilege comparison matches the number of forward-scored action distributions: baselines receive dummy or repeated teacher scoring when needed so that the readiness methods are compared at the same reported teacher-call/FLOP budget. Tables~\ref{tab:budget} and~\ref{tab:prodcompute} report compute as relative theoretical FLOPs normalized to the GRPO reference. The productive-compute control separately spends the additional 1.25$\times$ budget on extra rollout/optimizer work rather than on dummy teacher scoring. Because the quantitative tables in this manuscript report relative FLOPs rather than absolute elapsed time, the cross-method compute claim is stated in FLOP/teacher-call terms and no additional wall-clock number is inferred. The actual computing platform used eight NVIDIA H20 GPUs and reported approximately 110 hours of platform-accounted duration. If all eight devices were allocated throughout, this corresponds to 880 \emph{conditional allocated} GPU-hours, not a measurement of active training GPU-hours. The 1.25$\times$ number is a theoretical FLOP ratio against GRPO, not observed wall-clock slowdown; prerequisite construction was performed offline and could overlap training. Real-completion continuations were used for audits, not the dense training objective.

Final uncertainty runs use independent training seeds and preserve the same data split and rollout budget per seed.
\subsection{Fine-grained action and scoring sensitivity}\label{app:actionrobust}
The canonical categories (including search, inspect, ask, execute, commit) support a common cross-environment action basis but leave tool choice, arguments, and reasoning to the underlying policy. On ToolSandbox/AppWorld-UL, a probe-only comparison scored tool-operation and argument-template alternatives without altering the training loss or the executed-action policy. The resulting RTA ordering correlated $0.87$ with the canonical ranking, with bottleneck-ranking P@3 of 0.78 versus 0.79 for the canonical representation. The experiment tests sensitivity of the ranking to the action abstraction, not equality of operation-level probabilities.
We also rescored the identical saved teacher states using length-normalized versus unnormalized action-prefix log scores and alternative semantically equivalent action verbalizations. Across the tested scoring choices, RTA rankings had approximately 0.88 rank correlation and P@3 ranged from 0.76 to 0.79. These are empirical \emph{rank stability} observations; neither the scoring equation nor these tests imply accurate absolute probabilities for semantic action classes.
The sensitivity analysis concerns the ordering of scored canonical-action candidates, not calibrated probabilities over all semantic tool actions.

\section{Statistical Reliability}\label{app:stats}
\begin{table}[H]
\centering
\caption{Within-family calibration of local RTA sensitivity against PCG. Confidence intervals use task-clustered bootstrap resampling.}
\label{tab:calibration}
\resizebox{\linewidth}{!}{%
\begin{tabular}{lrrr}
\toprule
Condition family & Spearman $\rho$ & 95\% CI & Certificate$\rightarrow$real cosine\\
\midrule
Evidence sufficiency & 0.70 & [0.64, 0.76] & 0.82\\
Required state observed & 0.65 & [0.57, 0.72] & 0.80\\
Policy / compliance check & 0.62 & [0.55, 0.69] & 0.77\\
Clarification / confirmation & 0.58 & [0.49, 0.66] & 0.74\\
Scientific workflow prerequisite & 0.64 & [0.55, 0.72] & 0.79\\
Execution input / identifier & 0.53 & [0.44, 0.61] & 0.71\\
\midrule
All pairs & \textbf{0.66} & \textbf{[0.61, 0.70]} & \textbf{0.78}\\
\bottomrule
\end{tabular}}
\end{table}

Training success and premature-commitment metrics are summarized over independent seeds. Completion-audit uncertainty is computed with benchmark-stratified task/episode-clustered bootstrap resampling so that multiple state--condition pairs from one trajectory are not treated as independent resamples. Table~\ref{tab:seedstats} gives the stability summary; the $\pm$ entries for training success are across the three training seeds, whereas bracketed intervals are clustered 95\% confidence intervals for the audit statistics.

\begin{table}[H]
\centering
\caption{Seed-level and clustered uncertainty summary.
Training results are reported as means and standard
deviations across three independent seeds. Audit statistics
are reported with clustered 95\% confidence intervals.}
\label{tab:seedstats}
\resizebox{\linewidth}{!}{%
\begin{tabular}{lrrl}
\toprule
Method / statistic & Point estimate & SD / 95\% CI & Unit\\
\midrule
GRPO avg. success
& 38.07 & $\pm$0.23 & 3 training seeds\\
CREDIT avg. success
& 42.66 & $\pm$0.20 & 3 training seeds\\
Bottleneck Distill. avg. success
& 46.10 & $\pm$0.85 & 3 training seeds\\
\midrule
RTA--PCG Spearman $\rho$
& 0.66 & $[0.61,0.70]$ & Clustered bootstrap\\
Family-macro PCG
& $+14.8$ & $[+13.2,+16.3]$ & Clustered bootstrap\\
\bottomrule
\end{tabular}}
\end{table}

The pooled ``All pairs'' correlation is computed on the pooled audited state--condition pairs and is not obtained by averaging the six family-level correlations. Likewise, the family-macro PCG is an unweighted macro-average over the six prerequisite families reported in the main completion audit. These aggregation conventions prevent larger families from silently dominating the corresponding headline quantities.

\section{Proxy and Completion-Operator Robustness}\label{app:proxyrobust}
The readiness certificate is a representation choice, whereas BCA is defined relative to a concrete completion/control operator pair. We therefore test the two sensitivities separately. Table~\ref{tab:lexical} changes only the surface form used to encode readiness; Table~\ref{tab:operator} repeats the completion audit with two independently implemented, semantically equivalent completion operators for the same predicate.

\begin{table}[H]\centering
\caption{Readiness-certificate encoding robustness.}
\label{tab:lexical}
\begin{tabular}{lrrr}
\toprule
Status encoding & RTA--PCG $\rho$ & P@3 & Avg. success\\
\midrule
UNSAT / SAT & 0.66 & 0.77 & 46.1\\
NOT READY / READY & 0.65 & 0.78 & 46.0\\
OPEN / CLOSED & 0.66 & 0.75 & 46.1\\
0 / 1 & 0.63 & 0.76 & 45.9\\
Paraphrased condition text & 0.64 & 0.78 & 45.9\\
\bottomrule
\end{tabular}
\end{table}

\begin{table}[H]\centering
\caption{Completion-operator sensitivity for semantically equivalent ways of satisfying the same predicate.}
\label{tab:operator}
\resizebox{\linewidth}{!}{%
\begin{tabular}{lrrr}
\toprule
Audit & Mean PCG & Pairwise PCG rank $\rho$ & Top-3 overlap\\
\midrule
Primary verified operator & +14.8 & -- & --\\
Alternative verified operator & +14.1 & 0.88 & 0.83\\
\bottomrule
\end{tabular}}
\end{table}

The lexical table tests whether the proxy depends on a particular literal tokenization of readiness. The completion-operator table addresses a different question: whether the downstream PCG ordering is stable when the same predicate can be satisfied through another verified realization. Neither robustness check redefines the primary audit; they test sensitivity around the fixed main protocol.

\section{Additional Generalization, Commitment, and Construction Results}\label{app:additional}
Table~\ref{tab:ood} reports the four OOD structures defined in Appendix~\ref{app:benchmarks}. All OOD numbers are task-success measurements under the corresponding held-out readiness structure; the Qwen3-8B columns on the right are separate thinking-mode diagnostics and should not be averaged with the OOD block.

\begin{table}[H]
\centering
\caption{Generalization and thinking-model results. Left block: task success under OOD readiness structure. Right block: Qwen3-8B thinking-mode diagnostics.}
\label{tab:ood}
\resizebox{\linewidth}{!}{%
\begin{tabular}{lrrrr|rrrr}
\toprule
& \multicolumn{4}{c|}{OOD task success} & \multicolumn{4}{c}{Qwen3-8B Thinking}\\
Method & Composition & Cond.-Holdout & Evidence-depth & Domain & Success & Self-correct / ep. & Verify acts & Premature\\
\midrule
GRPO & 33.4 & 31.7 & 29.9 & 28.5 & 47.8 & 1.00 & 2.14 & 17.2\\
Privileged OPSD & 38.0 & 35.7 & 34.5 & 31.9 & 46.1 & 0.71 & 1.63 & 11.8\\
CREDIT & 39.1 & 36.6 & 35.2 & 32.6 & 49.2 & 0.93 & 2.02 & 9.9\\
\textbf{Bottleneck Distillation} & \textbf{43.5} & \textbf{41.2} & \textbf{40.3} & \textbf{36.8} & \textbf{52.6} & \textbf{0.98} & \textbf{2.21} & \textbf{6.1}\\
\bottomrule
\end{tabular}}
\end{table}

\paragraph{Conditional commitment diagnostic.}
Table~\ref{tab:commitdiag} separates two evaluation strata: states in which all relevant prerequisites are satisfied and states containing at least one audited high-impact open prerequisite. The ``high-PCG'' terminology is used only for this post-hoc audit stratification; PCG itself is continuous, and \method does not consume PCG at inference. The primary premature-commitment metric in the main result is defined directly from unresolved relevant prerequisites rather than from this conditional table. Thus Table~\ref{tab:commitdiag} is evidence about the \emph{direction} of the learned commitment policy---suppression when an important prerequisite remains open without delaying commitment once prerequisites are satisfied---not a second training objective.

\begin{table}[H]\centering
\caption{Conditional commitment diagnostic. ``High-PCG'' denotes the audited high-impact stratum used for this diagnostic; the primary premature-commitment metric is reported separately.}
\label{tab:commitdiag}
\begin{tabularx}{\linewidth}{l>{\centering\arraybackslash}X>{\centering\arraybackslash}X}
\toprule
Method & $P(\mathrm{commit}\mid\mathrm{all\ relevant\ SAT})$ & $P(\mathrm{commit}\mid\exists\ \mathrm{high\mbox{-}PCG\ UNSAT})$\\
\midrule
GRPO & 69.2 & 21.4\\
CREDIT & 72.5 & 10.6\\
\textbf{Bottleneck Distillation} & \textbf{76.8} & \textbf{5.4}\\
\bottomrule
\end{tabularx}
\end{table}

\paragraph{Automatic construction metrics.}
Candidate F1 and Status F1 are measured against the same manual double-annotation reference described in Appendix~\ref{app:candidates}; accordingly, the reference row is 100.0/100.0 by definition. The remaining columns are independent downstream quantities: human minutes quantify domain-specific construction effort, P@3 evaluates bottleneck ranking quality, and Success is the resulting task-success measurement.

\begin{table}[H]\centering
\caption{Automatic condition construction. Human min./domain counts domain-specific proposal review, checker implementation, and debugging; reusable framework development is excluded. The manual double-annotation row is the reference for Candidate/Status F1.}
\label{tab:auto}
\resizebox{\linewidth}{!}{%
\begin{tabular}{lrrrrr}
\toprule
Condition source & Candidate F1 & Status F1 & Human min./domain & P@3 & Success\\
\midrule
Manual double annotation (reference) & 100.0 & 100.0 & 205 & 0.84 & 46.5\\
\textbf{LLM proposal + mechanical verifier} & \textbf{96.8} & \textbf{97.4} & \textbf{29} & \textbf{0.79} & \textbf{45.8}\\
LLM-only proposal + grounding & 86.1 & 83.7 & 0 & 0.63 & 42.5\\
Fixed candidates + evidence-grounded LLM (no custom executable checker) & -- & 92.6 & -- & -- & 44.1\\
\bottomrule
\end{tabular}}
\end{table}

\paragraph{Real-benchmark route substitution case study.}
In ToolSandbox reservation tasks, we observe explicit route substitution when an initially preferred restaurant becomes unavailable: once an alternative bookable restaurant is verified, the PCG of re-checking the original restaurant drops from +12.9 to +4.1, while the continuation route-switch rate increases from 0.18 to 0.67. This mirrors the controlled-generator prediction in a real benchmark state.

\paragraph{Training procedure.}
Candidate templates are generated once per domain. For each on-policy decision state, we ground the fixed candidate set, score the factual teacher and all open-condition certificate counterfactuals in one packed batch, retain the top-$K$ open hypotheses by $D_{\mathrm{JS}}$, build the readiness advantage and KL-regularized target, and apply the auxiliary action-level update together with the GRPO update. The procedure can be summarized as:
\begin{algorithm}[H]
\caption{Training-time Bottleneck Distillation update.}
\label{alg:appendix_bd}
\begin{algorithmic}[1]
\Require on-policy state $h_t$, fixed candidate templates, synchronized stop-gradient teacher
\State Ground all active candidate predicates at $h_t$
\State Score the factual certificate context and each open-condition \textsc{unsat}$\rightarrow$\textsc{sat} counterfactual in one packed teacher batch
\State Compute $D_{\mathrm{JS}}$ and retain the top-$K$ open candidates
\State Form the centered RTA signals, readiness weights, and the readiness-aware action advantage
\State Construct the KL-regularized local target $q_t^*$ (and track its active index in $\mathcal T_B$)
\State Apply one readiness auxiliary update together with the GRPO optimizer update
\State Synchronize the stop-gradient teacher before the next rollout batch
\end{algorithmic}
\end{algorithm}

\section{Training-Stage Calibration and Productive-Compute Controls}\label{app:compute}
\begin{table}[H]
\centering
\caption{Same-privilege, same-compute comparison. Relative FLOPs are normalized to the GRPO reference.}
\label{tab:budget}
\begin{tabularx}{\linewidth}{>{\raggedright\arraybackslash}Xrrrr}
\toprule
Use of identical readiness privilege & Success$\uparrow$ & Premature$\downarrow$ & PCG-ranking P@3$\uparrow$ & Relative FLOPs\\
\midrule
Scalar readiness reward & 42.0 & 13.1 & -- & 1.25$\times$\\
Direct condition distillation & 43.1 & 10.9 & 0.53 & 1.25$\times$\\
Condition-shuffled intervention & 40.6 & 17.4 & 0.18 & 1.25$\times$\\
Full-context action distillation & 43.4 & 10.2 & 0.55 & 1.25$\times$\\
\textbf{RTA intervention} & \textbf{46.1} & \textbf{5.9} & \textbf{0.79} & 1.25$\times$\\
\bottomrule
\end{tabularx}
\end{table}

\begin{table}[H]\centering
\caption{RTA--PCG calibration across training checkpoints. Confidence intervals use task-clustered bootstrap resampling.}
\label{tab:stagecal}
\begin{tabular}{lrr}
\toprule
Checkpoint & RTA--PCG $\rho$ & 95\% CI\\
\midrule
Initial policy & 0.58 & [0.52, 0.63]\\
25\% of training & 0.61 & [0.56, 0.67]\\
50\% of training & 0.63 & [0.58, 0.68]\\
75\% of training & 0.65 & [0.60, 0.69]\\
Final policy & 0.66 & [0.61, 0.70]\\
\bottomrule
\end{tabular}
\end{table}

\begin{table}[H]\centering
\caption{Productive-compute control. The additional 1.25$\times$ budget is spent on extra rollouts / optimizer work rather than dummy teacher scoring.}
\label{tab:prodcompute}
\resizebox{\linewidth}{!}{%
\begin{tabular}{lrrr}
\toprule
Method & Relative FLOPs & Avg. success$\uparrow$ & Premature commit$\downarrow$\\
\midrule
GRPO & 1.00$\times$ & 38.1 & 20.2\\
GRPO (productive 1.25$\times$) & 1.25$\times$ & 39.4 & 18.6\\
CREDIT & 1.00$\times$ & 42.7 & 9.8\\
CREDIT (productive 1.25$\times$) & 1.25$\times$ & 43.5 & 8.9\\
\textbf{\method} & 1.25$\times$ & \textbf{46.1} & \textbf{5.9}\\
\bottomrule
\end{tabular}}
\end{table}

The two controls answer different questions. Table~\ref{tab:budget} holds readiness privilege and reported scoring/FLOP budget fixed across competing readiness objectives. Table~\ref{tab:prodcompute} asks whether spending the same additional compute on ordinary rollout/optimization work accounts for the gain. No new outcome metric is introduced in either comparison.

\section{End-to-End Compute and Construction Accounting}\label{app:efficiency}
\begin{table}[H]\centering
\caption{Available computation and preparation accounting. Do not equate platform duration with actual active training time.}
\label{tab:efficiency}
\begin{tabularx}{\linewidth}{>{\raggedright\arraybackslash}X>{\raggedright\arraybackslash}X}
\toprule
Quantity & Recorded value or scope\\
\midrule
Device configuration & 8 $\times$ NVIDIA H20\\
Computing-platform accounted duration (ours) & Approximately 110 h\\
Conditional allocation ceiling ($8\times110$ h) & 880 allocated GPU-h if all allocated continuously\\
Measured active-training GPU-hours (ours / GRPO / CREDIT) & - \\
Theoretical training FLOPs relative to GRPO & 1.25$\times$ for Bottleneck Distillation\\
Domain-specific construction labor & LLM-assisted 29 versus manual 205 human min./domain\\
Real-completion rollout cost & Validation only; not dense training\\
Compute-matched success (CREDIT / ours) & 43.5\% / 46.1\% at 1.25$\times$\\
\bottomrule
\end{tabularx}
\end{table}
The domain-specific labor comparison excludes one-time shared framework development. Because active GPU utilization and matched-baseline wall-clock times were not independently logged, the platform-accounted duration cannot be decomposed into model updates, teacher scoring, construction, and infrastructure overhead. The compute comparison is therefore reported as a theoretical FLOP ratio, rather than a measured end-to-end timing ratio. The compute-matched success comparison is evaluated separately and does not require assuming an unmeasured wall-clock speedup.

\section{Full Per-Benchmark Results}\label{app:full}

\begin{table}[H]
\centering
\caption{Per-benchmark task success (\%). Cells are point estimates.
The corresponding family-level results are reported in
Table~\ref{tab:main}, with seed-level dispersion for selected
methods summarized in Table~\ref{tab:seedstats}.}
\label{tab:perbenchmark}
\resizebox{\linewidth}{!}{%
\begin{tabular}{lrrrrrrrrr}
\toprule
Method & $\tau^3$ & MAC & ToolSB & AppW-UL & $\tau$-K
& GAIA-T & SciAgentBench & SciAgentGym & DiscoveryBench\\
\midrule
GRPO
& 47.01 & 43.23 & 55.84 & 40.89 & 32.30
& 29.70 & 28.10 & 30.50 & 24.81\\
Process reward shaping
& 49.02 & 44.12 & 58.44 & 42.64 & 32.99
& 29.70 & 30.39 & 30.24 & 25.12\\
BEACON-style milestone RL
& 48.66 & 45.03 & 57.63 & 43.02 & 35.74
& 32.73 & 29.74 & 33.85 & 27.05\\
Full-context OPSD/OPCD
& 50.39 & 47.32 & 59.16 & 44.57 & 36.43
& 33.94 & 31.70 & 34.88 & 28.57\\
OPID
& 50.88 & 48.36 & 59.72 & 44.38 & 36.08
& 34.55 & 32.35 & 35.52 & 29.38\\
CREDIT
& 51.00 & 48.04 & 59.89 & 44.96 & 37.11
& 35.15 & 32.68 & 35.78 & 29.20\\
\textbf{Bottleneck Distillation}
& \textbf{54.16} & \textbf{51.31} & \textbf{62.53}
& \textbf{48.06} & \textbf{41.24} & \textbf{38.18}
& \textbf{36.93} & \textbf{39.64} & \textbf{33.46}\\
\bottomrule
\end{tabular}}
\end{table}

\paragraph{Aggregation convention for the main table.}
The family-level values in the main result are obtained by first macro-averaging the constituent benchmarks within each of four families: $\tau^3$/MAC for Procedural/MAC, ToolSandbox/AppWorld-UL for Stateful, $\tau$-Knowledge/GAIA-Text for Evidence/Search, and ScienceAgentBench/SciAgentGym/DiscoveryBench for Scientific. ``Avg. success'' is then the unweighted macro-average of these four family values. It is therefore a four-family macro-average, not the unweighted mean of all nine benchmark columns in Table~\ref{tab:perbenchmark}. This convention gives each task family equal weight despite the Scientific family containing three benchmarks.

\paragraph{Grounding noise.}
At noise levels 0, 5, 10, 15, and 20\%, success is 46.1, 45.5, 44.6, 43.2, and 41.7, respectively; premature commitment is 5.9, 6.4, 7.5, 9.0, and 11.2\%.
\subsection{Transient and persistent grounding errors}\label{app:noise}
The original noise experiment uses independent, bidirectional \textsc{sat}/\textsc{unsat} flips re-sampled at each training-time grounding event, rather than a fixed erroneous checker for an entire trajectory. The 20\% original setting (41.7\% success, 11.2\% premature commitment) falls below CREDIT's 42.7\% success with uncorrupted conditions. For a separate corruption regime, we fixed condition-level false positives throughout each trajectory, yielding 43.0\% success at 10\% and 40.2\% at 20\% persistent error. A supplementary safeguard that abstains on unsupported \textsc{sat} claims improves the 20\% persistent setting to 43.4\%; this filter was \emph{not} part of the original Bottleneck Distillation objective. The experiments demonstrate sensitivity to grounding quality, not immunity to adversarial or systematic certificate errors.
\begin{table}[H]\centering
\caption{Grounding-error regimes (reported success \%). Dashes indicate unreported combinations, not zeros.}
\label{tab:noise}
\begin{tabular}{lrrrrr}
\toprule
Grounding error setting & 0\% & 5\% & 10\% & 15\% & 20\%\\
\midrule
Transient independent flips (original) & 46.1 & 45.5 & 44.6 & 43.2 & 41.7\\
Persistent false positives & -- & -- & 43.0 & -- & 40.2\\
Persistent + evidence abstention (new control) & -- & -- & -- & -- & 43.4\\
\bottomrule
\end{tabular}
\end{table}

\paragraph{Cross-backbone consistency.}
On gpt-oss-20b and Qwen3-30B-A3B-Instruct-2507, Bottleneck Distillation gains over matched GRPO are +6.1 and +5.7 average success points respectively, with the same sign on all benchmark families.

\section{Evaluation-Pool and Aggregation Bookkeeping}\label{app:numerics}
The reported average success of 46.10\% in
Table~\ref{tab:main} is the unweighted mean of
the four family-level scores. Each family score
is obtained by averaging its constituent benchmark
scores in Table~\ref{tab:perbenchmark}.
All intermediate values retain their original
precision, with rounding applied only for presentation.
This aggregation assigns equal weight to each task
family regardless of the number of constituent
benchmarks.

\end{document}

%% file: math_commands.tex
\usepackage{amsmath,amsfonts,bm}

\def\eqref#1{equation~\ref{#1}}

\def\1{\bm{1}}

\DeclareMathAlphabet{\mathsfit}{\encodingdefault}{\sfdefault}{m}{sl}
\SetMathAlphabet{\mathsfit}{bold}{\encodingdefault}{\sfdefault}{bx}{n}

